\documentclass[journal]{IEEEtran}

\usepackage{hyperref}
\usepackage{url}
\usepackage{graphicx}
\usepackage{multirow}
\usepackage{amsmath,amssymb,amsfonts}
\usepackage{amsthm}
\usepackage{mathrsfs}
\usepackage{xcolor}
\usepackage{textcomp}
\usepackage{manyfoot}
\usepackage{booktabs}
\usepackage{algorithm}
\usepackage{algpseudocode}
\usepackage{listings}
\usepackage{multirow}
\usepackage{tabularx}
\usepackage{cleveref}
\usepackage{comment}
\usepackage{tikz}
\usepackage{makecell}
\usepackage{arydshln}
\usepackage{dashrule}
\usetikzlibrary{positioning}
\usepackage{subcaption}
\usepackage[inkscapelatex=false]{svg}

\newcommand{\eg}{\textit{e}.\textit{g}.,\ }
\newcommand{\ie}{\textit{i}.\textit{e}.,\ }

\title{Tapering Neural Networks with Temporally Aggregated First-Order Importance}

\author{ Ida Åkerholm \& Orcun Goksel \\ Department of Information Technology, Uppsala University, Uppsala, Sweden 
\thanks{Funding provided by Swedish Research Council grant 2024-05664.
Computational resources were provided in part by the National Academic Infrastructure for Supercomputing in Sweden (NAISS), funded by the Swedish Research Council.}}

\begin{document}

\maketitle

\begin{abstract}
In gradual pruning, the network architecture is compressed simultaneously while learning the network parameters.
Importance scoring of the parameters to prune allows them to be compared, \eg for ranking to cull a desired parameter set at a given pruning instance.
In this paper, we propose Temporal Aggregation of Parameter Effects for Reduction (TAPER), which uses an effective first-order estimation of weight importance on lost network capacity while aggregating importance scores for statistical robustness of gradual pruning decisions to batch variations.
TAPER is evaluated favorably against the state of the art in gradual pruning using established metrics on standard image-classification datasets, CIFAR and ImageNet.
It performs well both for pruning simpler CNNs such as VGG and ResNet as well as more complex architectures such as ConvNeXt.
Since network accuracy metrics compound major effects from training choices with pruning criteria, we also introduce Pruning Impact (PrIm) as a differential metric for assessing pruning criteria better isolated from cumulative training effects.
\end{abstract}


\section{Introduction}
In deep learning, over-parameterized networks are often used to capture patterns in the data.
However, this approach leads to large networks and suboptimal training and inference times.
Further, strong regularization techniques need to be used to avoid overfitting.
The need for smaller and more efficient AI models is increasing with the widespread use of large AI models in daily life. 
Several methods for compressing networks and increasing efficiency have been proposed, including neural architecture search, quantization, and pruning.
Given a dense network, pruning aims to find and remove the least important parts to create a smaller architecture adapted to the given task.
Pruning for adapting network architectures was first proposed quite early, around the times of early neural networks themselves. 
Seminal initial works include Optimal Brain Damage (OBD)~\cite{lecun1989optimal} and Optimal Brain Surgeon (OBS)~\cite{hassabi1992OBS}.
State-of-the-art gradual methods use weight and gradient information separately in consecutive stages~\cite{liu2021granet, zhu2025fggp}, but not jointly.
Other recent work on dynamic sparse training targets high-sparsity regimes using an existing pruning criterion in a specific architectural setting with dynamic ReLU activations and weight sharing~\cite{li2025east}.

In this work, we develop and study state-of-the-art metrics for unstructured gradual pruning in high-sparsity regimes.
By combining aggregated weight and gradient magnitude information into a single metric, we create a simpler metric with better performance. We name this method TAPER (Temporal Aggregation of Parameter Effects for Reduction).
The main contributions of our work include: (1)~TAPER, a gradual-pruning importance score aggregating gradient and weight magnitudes \emph{separately} over time rather than their product; (2)~evaluation on several datasets and network architectures with ablations, showing the largest gains at extreme sparsities; and (3)~Pruning Impact, an analysis tool for instantaneous comparison of importance scores.

\section{Background}
With the development of deep neural networks and CNNs, model size and training/inference times multiplied.
Around the same time, results of pruning showed that it was possible to reduce the number of connections in AlexNet from 61 million to 6.7 million without loss of performance~\cite{han2015learningweights}.
Since then, pruning has advanced to be a broad field of research, including \emph{structured pruning}, which removes structural elements such as neurons or convolutions, hence sets of parameters altogether, and \emph{unstructured pruning}, which removes individual weights.
For decisions on the elements and timing to prune, importance scores and schedules have been widely studied. 
 
\subsection{Pruning Schedules} 
Pruning can be performed before~\cite{lee2019snip}, after~\cite{lecun1989optimal}, or during training~\cite{zhu2017prunepruneexploringefficacy}.
Pruning after training often requires iterations of pruning and training to reach high accuracy~\cite{lecun1989optimal}, 
whereas pruning before training avoids the overhead of training the full dense network~\cite{lee2019snip} but yields a data-independent pruning mask that can degrade the performance of the final network~\cite{kumar2024nofree}.
To combine the advantages of both pruning before and pruning after training, gradual pruning was proposed~\cite{zhu2017prunepruneexploringefficacy}.
In gradual pruning, the training and pruning schemes are combined, so the network is gradually pruned during training.
Pruning at a fixed interval of $\Delta t$ batches and utilizing a cubic schedule for determining the number of weights to remove at each pruning step was proposed by~\cite{zhu2017prunepruneexploringefficacy}, and has been adopted as the standard for gradual pruning since~\cite{liu2021granet, zhu2025fggp}.

A recent paper suggests a novel pipeline for efficient iterative pruning by reducing the cost of fine-tuning after each iteration of parameter removal~\cite{hu2025icepruning}.
Their method utilizes the difference in accuracy directly before and after pruning to investigate the damage made by pruning and judge if fine-tuning is needed. 

\subsection{Importance scores}\label{sec:importance}
Importance scores are used to rate the importance of weights or structured elements to remove.
For structured pruning, it is common to calculate importance at the weight level and then aggregate to evaluate the influence of convolutions~\cite{li2017convnet} or other structural elements.

A simple score for ranking is weight magnitude, first proposed by~\cite{han2015learningweights}.
This metric was also used in the Lottery Ticket Hypothesis paper~\cite{frankle2019lth}, where networks are iteratively pruned and, after pruning, the weights are reset to the original initialized values before the compressed network is trained until convergence. 
In later research, weight magnitude pruning is combined with regularization to improve performance~\cite{wang2020IncReg, Zhou2024ProgReg}.
Early gradual pruning methods such as gradual magnitude pruning (GMP) also relied on simple weight magnitude as a metric~\cite{zhu2017prunepruneexploringefficacy}.

A more refined approach is to utilize a second-order Taylor approximation to estimate the impact of weight removal. 
OBD~\cite{lecun1989optimal} formalizes the change $\delta E$ in loss when removing parameter $w_i$ using the following Taylor approximation: 
\begin{equation}
\resizebox{0.9\columnwidth}{!}{$\displaystyle
\delta E = \underbrace{\sum_i g_i\delta w_i}_{\text{first-order}}
 + \underbrace{\frac{1}{2}\sum_{i}h_{ii}\delta w_i^2 + \frac{1}{2}\sum_{i\neq j}h_{ij}\delta w_i \delta w_j}_{\text{second-order}}
 + \underbrace{O(\delta w^3)}_{\text{higher-order}}
$}.
\label{eq:taylor}
\end{equation}
In OBD, pruning is applied to a converged network, and therefore the gradient is assumed to be zero. 
Thus, the first-order term can be disregarded, and only the diagonal of the Hessian is used.
OBS~\cite{hassabi1992OBS} extended this idea by using the full Hessian, including its off-diagonal elements, to compute an update of the remaining weights that compensates for each removed parameter.
The OBS framework has inspired numerous pruning algorithms, including one-shot pruning methods for LLMs~\cite{frantar2023sparsegpt, ling2024slimgpt}.
Second-order scores can also be approximated from gradients alone by replacing Hessian with empirical Fisher information~\cite{singh2020woodfisher}.

For gradual pruning, where a network is pruned before it has converged, state-of-the-art methods also combine weight and gradient information in some form. 
GraNet~\cite{liu2021granet} combines GMP with the prune-and-regrow step of RigL~\cite{evci2020rigging}, which is a dynamic fixed-sparsity training method that periodically replaces smallest-magnitude weights in each layer with the inactive weights that have the largest gradient magnitude. 
So, the replacement step is a sparsity-preserving connectivity reconfiguration, while the entire process can be interpreted as pruning twice and adding once. 
FGGP~\cite{zhu2025fggp}, in contrast, does not allow replacement. 
It ranks weights by both weight and gradient magnitude in a two-step selection process.
Gradient magnitude was combined previously with weight magnitude for pruning before training, in methods such as SNIP~\cite{lee2019snip} and SynFlow~\cite{tanaka2020synflow}.

In~\cite{molchanov2019importance}, it was empirically demonstrated for structured pruning of filters that a quadratic function of the first-order Taylor-expansion term, aggregated using an exponential moving average (EMA), can be useful for ranking even when pruning a converged network.
Movement pruning~\cite{sanh2020movement} similarly used an aggregated first-order term for pruning of pretrained models aiming at transfer learning via fine-tuning.
Likewise, PLATON~\cite{zhang2022platon} accumulates first-order information using EMAs for pruning as a model fine-tuning post-process. 
PLATON also tracks temporal variations in accumulated values to avoid pruning parameters whose importance estimates are unstable.
These all operate on pretrained networks, and hence
suggest that the first-order term can be informative even in converged networks.
Further, these works all accumulate the \emph{entire} first-order score: \cite{molchanov2019importance} $(g_i\cdot w_i)^2$ with an EMA, \cite{sanh2020movement} ($-w_i \cdot g_i$) as a signed score through backpropagation, and \cite{zhang2022platon} \big($|w_i \cdot g_i|$\big) with an EMA of the absolute value.

In contrast, our proposed TAPER aggregates weight and gradient magnitudes separately before combining them, which we empirically show to be more effective in our ablation study.
Further, we study first-order approximation in gradual pruning, \ie training in non-converged settings in contrast to the methods above. Note that the first-order term is theoretically more relevant in such a setting where gradients are not yet stabilized.

\section{Methods}
A neural network $f$, parameterized $\Theta  = \{w_1,w_2,...,w_n\} \cup \{b_1,b_2,...,b_m\}$ with $n$ weights and $m$ biases can be trained on a dataset $D = \{(x_1, y_1), (x_2, y_2), ..., (x_K, y_K)\}$ with samples $x_r$ and labels $y_r$.
This is an optimization problem with the goal of minimizing \begin{equation}
    \min_{\Theta} L = \sum_{r=1}^{K}l(f(x_r; \Theta), y_r)\,.
\end{equation}
Here, $l(\cdot, \cdot)$ denotes the loss function chosen to evaluate how close the prediction of $f$ is to the ground truth $y_r$.
A simple solution to the above optimization problem iteratively updates network parameters in the direction of the negative gradient, $-g$, known as gradient descent.
Many sophisticated alternatives are extensions and variations involving gradients.

\subsection{First-Order Taylor Approximation for Importance Scoring}
In contrast to early works exploiting near-zero gradients of converged networks, gradual pruning cannot omit gradients as the network is not yet converged, which can make the first-order term in~\Cref{eq:taylor} the leading term, especially when the weight magnitudes are sufficiently small.
Unlike the Hessian in the second-order terms, the gradients are already calculated for backpropagation, hence allowing for efficient implementations for importance ranking.
Indeed, the utility of added information from gradients was demonstrated for gradual pruning in~\cite{liu2021granet,zhu2025fggp}. 
Since gradients may vary a lot from batch to batch and may also temporarily vanish several times during network training, earlier works used them as part of multi-step decisions, by ranking them separately before \cite{zhu2025fggp} or after \cite{liu2021granet} the weights.

In this work, we propose an importance score inspired by the first-order approximation of the OBD Taylor expansion in~\Cref{eq:taylor}.
By omitting the higher-order terms, this yields the following importance score approximation: $\hat I(w_i) = |g_i| \cdot |w_i|$\,.

Note that multiplication can easily amplify noise from gradient values that vary between batches.
Furthermore, when weights temporarily cross zero, \eg when switching their sign early in training, the importance score would vanish even if the instantaneous gradient magnitude is relatively large, risking removing crucial parts of the network.
To prevent such damage, we propose to use the expected values of the terms over longer temporal horizons for statistically removing the effects of noise via aggregation.
To that end, we calculate the mean values of weight and gradient magnitudes throughout a predefined number of training iterations.
The resulting TAPER importance score is:
\begin{equation}
    I(w_i) = \langle|g_i|\rangle \cdot \langle|w_i|\rangle\,,
\end{equation}
where $\langle \cdot \rangle$ denotes the mean.
Prior first-order methods (\Cref{sec:importance}) aggregate the \emph{entire} product; as \mbox{$(g_i \cdot w_i)^2$}~\cite{molchanov2019importance}, $-w_i \cdot g_i$~\cite{sanh2020movement}, or $|w_i \cdot g_i|$~\cite{zhang2022platon}.
TAPER instead aggregates weight and gradient magnitudes separately before combining them.
For a plain mean of the absolute product, the two scores differ exactly by a covariance term, $\langle|g_i|\cdot|w_i|\rangle = \langle|g_i|\rangle\cdot\langle|w_i|\rangle + \mathrm{Cov}(|g_i|,|w_i|)$, which TAPER discards; our ablation shows this to be more effective.

\subsection{Pruning and Training Schedules}
In gradual pruning, the network is pruned and trained simultaneously, with sparsity increasing progressively. 
Once the last pruning step is complete, a training-only phase without any pruning, commonly called fine-tuning, usually follows to help the model recover from the damage, hence accuracy loss, caused by pruning.
During training, at every pruning iteration $t$, \ie every $\Delta t$ batches, pruning removes a number of parameters to gradually increase sparsity from its initial value to the intended target level.
Following earlier gradual pruning methods such as GraNet and FGGP, we schedule sparsity with a cubic function~\cite{zhu2017prunepruneexploringefficacy}.
Whereas these and other gradual pruning works generally used a stepwise decaying learning rate (LR) for the optimizer during training, TAPER instead uses a cosine LR decay, motivated by its recent success in models such as ConvNeXt~\cite{liu2022convnext}.

\subsection{Assessing the impact of pruning}\label{sec:pi}
When evaluating and comparing pruning methods, the results are affected not only by importance scoring but also by a combination of training hyperparameters and pruning/training scheduling.
Evaluation in the literature is, however, often performed by comparing merely the final accuracies between different approaches.
The importance score is commonly credited when a pruning algorithm is successful, although the above approach may fail to isolate the cause, since the results are easily confounded by cross interactions between the importance score choices, training hyperparameters, the pruning and training scheduling, among others.
Recent research also emphasizes the importance of the learning rate for recovery of pruned models~\cite{liu2023optimizinglr, wang2023trainability}, further highlighting the need for evaluation methods that isolate the performance of the importance score.
Indeed, a superior importance score paired with a too-low LR during later pruning iterations and a short fine-tuning preventing recovery might result in inferior pruning performance compared to a poorer importance score run with a better training configuration~\cite{le2021network}.

To evaluate the instantaneous effect of pruning, we propose comparing the direct change when pruning is applied, which is termed Pruning Impact (PrIm).
PrIm at pruning iteration $t$ is defined as $c_t = a^{-}_{t+1} - a^{+}_{t}$,
where $-$ and $+$ indicate the beginning and end of a training sequence uninterrupted by pruning.
Then, $a^{+}_{t}$ and $a^{-}_{t+1}$ denote the test accuracies of the model directly before and after pruning without parameter updates from training.
This metric is similar to the metric used by~\cite{hu2025icepruning} to determine when fine-tuning is needed.
Herein, we utilize PrIm to analyze pruning effects during training.
To compare methods across entire training episodes, mean PrIm is calculated as $c = \frac{1}{n}\sum_{t=1}^n c_t$ with $n$ denoting the number of pruning iterations.

\section{Experiments and Results}
To evaluate the proposed method, we use architectures and datasets of different complexity. 
Our experiments include the following architecture/dataset pairs: VGG19/CIFAR10, VGG19/CIFAR100, ResNet50/CIFAR100, ConvNeXt--Tiny/Tiny--ImageNet and ConvNeXt--Tiny/ImageNet--1K. 
We use the first three to enable comparison with previous papers, and we evaluate pruned VGG and ResNet models at target sparsities from 98 to 99.95\% to overlap with previous gradual-pruning results and to use higher sparsities for clearer method separation. 
We also include experiments on ConvNeXt--Tiny as a modern, state-of-the-art architecture.
All experiments are performed starting with a dense network.

\paragraph{Implementation}
All methods use the same number of pruning and fine-tuning epochs for a given dataset, and weights are pruned using a global ranking across layers. 
GraNet and FGGP results were obtained with their public codebases.
Our own implementation was built on the FGGP codebase.
The training hyperparameters are listed in Appendix \ref{apx:train_conf}. 
All experiments were run with three seeds, and we report mean $\pm$ standard deviation (std). 
TAPER is implemented in PyTorch\,2 using the \texttt{torch.nn.utils.prune} package.

For CIFAR10 and CIFAR100, we use VGG19 and ResNet50, replicate the training setup of~\cite{liu2021granet} and prune all layers.
For Tiny--ImageNet and ImageNet--1K, we use ConvNeXt--Tiny. 
For Tiny--ImageNet, we reduce the kernel size and stride of the first convolution from 4 to 2 to match the lower input resolution; for ImageNet--1K, the architecture is unchanged. 
In ConvNeXt, the first convolutional layer and the final classification layer are kept dense, and sparsity is computed as the fraction of pruned to prunable parameters.

TAPER uses cosine LR decay in all experiments. 
For GraNet, we keep the original stepwise (stw) schedule with decays at epochs 80 and 120 for CIFAR, and use cosine decay for ImageNet. 
The individual contributions of the LR schedule, importance scoring, and other components are examined in the ablation study.

For TAPER, $\Delta t$ is set to a whole number of epochs so that all batches contribute equally to the temporally aggregated importance score: 1 epoch for CIFAR10 and CIFAR100, 4 epochs for Tiny--ImageNet, and 1 epoch ($\Delta t = 5004$ batches) for ImageNet--1K, given its large number of batches per epoch. 
On CIFAR10 and CIFAR100, GraNet and FGGP use $\Delta t = 1000$ batches, following their original setups. 
On ConvNeXt, GraNet uses the same $\Delta t$ as TAPER.

\paragraph{Experiment 1} We begin by comparing TAPER in~\Cref{tab:baselines} against state-of-the-art pruning methods for a 98\% sparse ResNet50 trained on CIFAR100, as 
\begin{table}
    \centering
    \caption{Test accuracy of ResNet50 trained on CIFAR100 and pruned to 98\% sparsity. Baselines are reported from~\cite{liu2021granet}, except for DST-EE, which is from the original work, and FGGP, which was reproduced by us. Results are reported as (mean $\pm$ std), and bold indicates the results within std of the best.}
    \def\arraystretch{1.2}
    \resizebox{\columnwidth}{!}{\begin{tabular}{|l l|c|}
         \hline
         Approach & Method & Accuracy \\
         \hline
         Pruning at Init. & SNIP~\cite{lee2019snip} & 58.43\phantom{ $\pm$ 0.27}
         \\
         & SynFlow~\cite{tanaka2020synflow}& 62.17\phantom{ $\pm$ 0.27} \\
         \hline
         Dynamic-Sparse & RigL~\cite{evci2020rigging} & 75.06 $\pm$ 0.27\\
         &DST-EE~\cite{huang2023dstee} & 75.68 $\pm$ 0.11\\
         \hline
         Gradual Pruning& GMP~\cite{zhu2017prunepruneexploringefficacy} &75.58 $\pm$ 0.20 \\
         &GraNet~\cite{liu2021granet}& \textbf{76.10 $\pm$ 0.20}\\
         & FGGP~\cite{zhu2025fggp} & 75.33 $\pm$ 0.76 \\
         &TAPER (ours) & \textbf{76.24 $\pm$ 0.45}\\
         \hline
    \end{tabular}}
    \label{tab:baselines}
\end{table}
this is one of the most commonly used settings for pruning evaluation. 
In this setting, TAPER performs similarly to and marginally better than GraNet, which together are superior to other compared approaches.

Further, we compare TAPER in~\Cref{tab:east} with state-of-the-art in high sparsity regimes, in particular against EAST~\cite{li2025east} and the baselines reported therein.
EAST adopts RigL's magnitude-based prune-and-regrow scheme within an architecture using Dynamic ReLU phasing and weight sharing.
The latter two contribute substantially to EAST's high-sparsity performance, however by increasing the model's inference cost, since at equal reported sparsity, EAST may require many more actual FLOPs than a conventionally pruned network.
Accordingly, depending on how sparsity is reported, results might have favored EAST. 
Notwithstanding, as shown in~\Cref{tab:east}, TAPER outperforms EAST in these high-sparsity regimes.
Since EAST's modifications are orthogonal to the choice of pruning criterion, they could in principle be combined also with TAPER.
\begin{table}
    \centering
    \caption{Comparison of pruning algorithms when pruning ResNet50 trained on CIFAR100 to high sparsities. Baseline results are taken from~\cite{li2025east}, except for results marked by * which are produced by us.}
    \resizebox{\columnwidth}{!}{\begin{tabular}{|c|c c c|}
        \hline
          & \multicolumn{3}{c|}{Sparsity} \\
         Pruning Method & 99.95\% & 99.90\% & 99.00\% \\ 
        \hline
         SynFlow~\cite{tanaka2020synflow} & 9.40 $\pm$ 3.92 & 12.07 $\pm$ 10.21 & 48.91 $\pm$ 1.48\\
         SET~\cite{mocanu2018set} & 1.26 $\pm$ 0.28 & 8.59 $\pm$ 2.61 & 70.35 $\pm$ 0.11 \\
         RigL~\cite{evci2020rigging} & 7.02 $\pm$ 5.33 & 51.90 $\pm$ 0.62 & 70.50 $\pm$ 0.32\\
         EAST~\cite{li2025east} & 45.55 $\pm$ 0.43 & 56.76 $\pm$ 0.22 & 71.04 $\pm$ 0.15\\
         GraNet*~\cite{liu2021granet} & 19.23 $\pm$ 0.69 & 55.36 $\pm$ 0.79 & 74.08 $\pm$ 0.82 \\
         TAPER (ours) & \textbf{51.18 $\pm$ 0.75} & \textbf{62.44 $\pm$ 0.49} & \textbf{74.89 $\pm$ 0.04} \\
         \hline
    \end{tabular}}
    \label{tab:east}
\end{table}
\paragraph{Experiment 2} Further experiments compare TAPER against its two closest contestants, GraNet and FGGP, for different datasets, network architectures, and at higher sparsities up to 99.95\%.
Here, we compare the methods in their originally proposed settings, \eg keeping their original learning rate schedules and pruning steps.
Since the latter methods do not have results published for all these setting combinations, we run them using their own proposed settings.
On both CIFAR datasets, TAPER performs competitively at all tested sparsity levels with results comparable to or superior to the state of the art, as seen in~\Cref{tab:cifar}.
\begin{table*}
    \centering
    \caption{Test accuracy (mean $\pm$ std) on CIFAR10 (C10) with VGG19 and CIFAR100 (C100) with VGG19 and ResNet50, trained to different sparsity levels.
    Bold indicates the results within std of the best score in that experimental setting.
    Comparative experiments matching the learning rate and pruning step of TAPER are marked with $\dagger$. The accuracy of the dense network on C10 is 93.90$\pm$0.14, and on C100 it is 74.74$\pm$0.18 for VGG19 and 78.58$\pm$0.41 for ResNet50.}
    \label{tab:cifar}
    \def\arraystretch{1.25}
    \resizebox{\textwidth}{!}{\begin{tabular}{c|c|cccccc|}
        \hline
        & \multirow{2}{*}{\makecell{Pruning\\Method}}&\multicolumn{6}{c|}{Sparsity} \\
        & & 99.95\,\% & 99.90\,\% & 99.80\,\% & 99.50\,\% & 99.00\,\% & 98.00\,\% \\
        \hline\hline
        \multirow{3}{*}{\rotatebox{90}{\makecell{\textbf{C10}\\VGG19}}} &         TAPER & \textbf{84.64 $\pm$ 1.09} & \textbf{89.43 $\pm$ 0.19} & \textbf{91.35 $\pm$ 0.14} & \textbf{93.16 $\pm$ 0.10} & \textbf{93.59 $\pm$ 0.08} & \textbf{93.91 $\pm$ 0.13} \\
        & GraNet & \textbf{83.75 $\pm$ 0.73} & 88.77 $\pm$ 0.43 & 90.97 $\pm$ 0.16 & 92.51 $\pm$ 0.09 & 93.15 $\pm$ 0.04 & 93.55 $\pm$ 0.02 \\
        & FGGP & $81.59 \pm 0.93$ & $87.94 \pm 0.13$ & \textbf{91.22 $\pm$ 0.28} & $92.66 \pm 0.13$ & $93.24 \pm 0.12$ & $93.67 \pm 0.14$ \\
        \hline\hline
        \multirow{3}{*}{\rotatebox{90}{\makecell{\textbf{C100}\\VGG19}}} & 
        TAPER & \textbf{29.00 $\pm$ 5.05}  & \textbf{55.01 $\pm$ 0.69} & \textbf{64.99 $\pm$ 0.47} & \textbf{69.67 $\pm$ 0.37} & \textbf{71.38 $\pm$ 0.28} & \textbf{72.30 $\pm$ 0.16} \\
        & GraNet & \textbf{26.27 $\pm$ 6.96} & 40.33 $\pm$ 2.46 & 63.91 $\pm$ 0.59 & \textbf{69.44 $\pm$ 0.32} & 71.01 $\pm$ 0.13 & \textbf{72.23 $\pm$ 0.23}\\
        & FGGP & \textbf{25.08 $\pm$ 1.32}  & 51.65 $\pm$ 0.49 & 62.00 $\pm$ 0.16  & 68.98 $\pm$ 0.28 & 70.82 $\pm$ 0.20  & 71.87 $\pm$ 0.31\\
        \hline\hline
        \multirow{7}{*}{\rotatebox{90}{\makecell{\textbf{C100}\\ResNet50}}} & TAPER & \textbf{51.18 $\pm$ 0.75} & \textbf{62.44 $\pm$ 0.49} & \textbf{69.28 $\pm$ 0.39} & \textbf{73.34 $\pm$ 0.14} & \textbf{74.89 $\pm$ 0.04} & \textbf{76.24 $\pm$ 0.45} \\
        & GraNet & 19.23 $\pm$ 0.69 & 55.36 $\pm$ 0.79 & 67.42 $\pm$ 0.95 & 72.65 $\pm$ 0.85 & 74.08 $\pm$ 0.82 & 74.97 $\pm$ 0.75\\
        & FGGP & 38.07 $\pm$ 0.42 & 53.74 $\pm$ 0.57 & 64.97 $\pm$ 0.71 & 71.98 $\pm$ 0.69 & 74.50 $\pm$ 0.62  & 75.33 $\pm$ 0.76 \\
        & GMP & 15.55 $\pm$ 8.82 & 48.37 $\pm$ 0.60 & 63.60 $\pm$ 0.72 & 71.59 $\pm$ 0.70 & 74.10 $\pm$ 0.72 & 75.20 $\pm$ 0.67 \\ \cline{2-8}
        & GraNet$^\dagger$ & \phantom{0}8.60 $\pm$ 7.17 & 32.09 $\pm$ 4.32 & 68.49 $\pm$ 0.45 & 73.12 $\pm$ 0.42 & 73.87 $\pm$ 0.49 & 75.09 $\pm$ 0.72 \\
        & FGGP$^\dagger$ & 43.02 $\pm$ 0.19 & 57.83 $\pm$ 0.39 & 67.17 $\pm$ 0.37 & 71.96 $\pm$ 0.04 & 73.80 $\pm$ 0.15 & 74.56 $\pm$ 0.29\\
        & GMP$^\dagger$ & 33.38 $\pm$ 0.66 & 53.84 $\pm$ 0.43 & 65.05 $\pm$ 0.18 & 71.71 $\pm$ 0.61 & 73.87 $\pm$ 0.14 & 75.18 $\pm$ 0.71 \\
        \hline
    \end{tabular}}
\end{table*}
When pruning VGG19 to very high sparsities, GraNet and TAPER perform similarly, but when pruning ResNet50, TAPER outperforms previous methods at all tested sparsities. 
GraNet results in~\Cref{tab:cifar} were obtained with its public code, which is seen to perform 1.1\,pp below its published value of 76.10$\pm$0.20 at 98\%, which we attribute to run-to-run variance.

For comparison,~\Cref{tab:cifar} also includes CIFAR100/ResNet50 results for GMP, GraNet and FGGP run with the same learning-rate schedule and pruning step as TAPER (cosine decay, $\Delta t = 1$ epoch), marked by $\dagger$. 
TAPER remains best at all sparsities, with the largest margins for $\geq$$99.9\%$. The matched setting improves FGGP and GMP at extreme sparsities, while GraNet improves at moderate sparsities but becomes unstable for $\geq$$99.9\%$.

\paragraph{Experiment 3} Tiny--ImageNet and ImageNet-1K classified with  ConvNeXt--Tiny provide challenging dataset--network pairs for pruning, with larger images,  a more complex architecture, and 200 and 1000 classes, respectively. 
For these tasks, TAPER is compared in~\Cref{tab:convnext_imagenet} against the closest-performing baseline method, GraNet, using the same LR decay and $\Delta t$ for both methods. 
\begin{table*}
    \centering
    \caption{Test accuracy as mean$\pm$std at different sparsity levels (reported as fraction of pruned over prunable parameters) of ConvNeXt--Tiny trained on Tiny--ImageNet and ImageNet-1K with cosine LR decay (dense network accuracies are 63.64 $\pm$ 0.52 for tiny-ImageNet and 79.68 $\pm$ 0.33 for ImageNet-1K).
    }
    \label{tab:convnext_imagenet}
    \def\arraystretch{1.2}
    \resizebox{\textwidth}{!}{\begin{tabular}{|c|c c c c c|c c c|}
        \hline
        Pruning&\multicolumn{5}{c|}{Tiny-ImageNet}&\multicolumn{3}{c|}{ImageNet-1K}\\
        Method & 99\,\% & 98\,\% & 95\,\% & 90\,\% & 80\,\% &99.9\% & 99.0\% & 90.0\%\\
        \hline
        TAPER & \textbf{50.24 $\pm$ 0.60} & \textbf{55.92 $\pm$ 0.37} & \textbf{60.49 $\pm$ 0.28} & \textbf{61.87 $\pm$ 0.40} & \textbf{62.40 $\pm$ 0.18} & \textbf{34.62 $\pm$ 0.48} & \textbf{55.96 $\pm$ 0.46} & \textbf{72.73 $\pm$ 0.36}\\
        GraNet & 40.45 $\pm$ 0.72 & 49.58 $\pm$ 0.20 & 57.63 $\pm$ 0.44 & 60.59 $\pm$ 0.11 & 61.80 $\pm$ 0.28 & \phantom{0}0.10 $\pm$ 0.00 & 37.38 $\pm$ 2.83 & 69.97 $\pm$ 0.41 \\
        \hline
    \end{tabular}}
\end{table*}
TAPER appears superior in all tested settings, and in particular with more complex tasks with increasing sparsities, \ie reduced model capacity.
Indeed, TAPER substantially outperforms GraNet at higher sparsities on both datasets, as GraNet performance deteriorates relatively much faster with increasing sparsity. 

\begin{figure*}
    \centering
      \includegraphics[width=\textwidth]{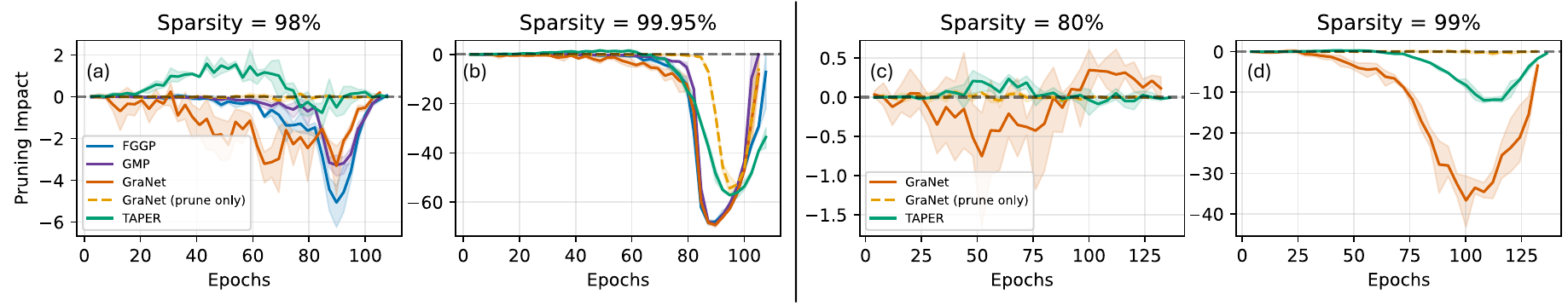}
    \caption{Pruning impact at every pruning step for runs with different aimed sparsities. 
   Average PrIm over three seeds at every pruning step is presented for the highest and lowest tested sparsities in (a-b)~for CIFAR100 with all methods using a pruning step $\Delta t$ of 1000 batches and in (c-d)~for Tiny--ImageNet with a pruning step $\Delta t$ of 4 epochs. Min and max are shown shaded.}
    \label{fig:pruning_impact_epoch}
\end{figure*}

\paragraph{Experiment 4} 
We compare the pruning impact (PrIm) of different methods.
On CIFAR 100, TAPER is compared against FGGP and GraNet using their pruning step of $\Delta t=1000$, for a direct PrIm comparability at the same cadence. 
Each method kept its own learning-rate schedule. 
On Tiny-ImageNet, TAPER is compared against GraNet using the training setup in Experiment~3. 
\Cref{fig:pruning_impact_epoch} shows PrIm at each pruning iteration, averaged over three seeds, for CIFAR100 (a–b) and Tiny-ImageNet (c–d).

TAPER and FGGP only prune, and of the two, TAPER degrades network performance less, as measured by PrIm. 
For GraNet, we measure PrIm in two ways: after pruning alone, and after pruning and replacement. 
With replacement included, GraNet degrades performance more than TAPER, while after pruning alone, it degrades performance less at higher sparsities. 
A likely reason is that replacement initializes new weights at zero. 
If these new weights stay near zero, they will be pruned in the subsequent iteration with little effect on network performance, making the pruning step appear less damaging on its own.
Indeed, a deeper analysis (see \Cref{apx:granet-regrow} and \Cref{fig:repruned}) reveals that, for GraNet with ResNet50 on CIFAR-100 aiming for 98\% sparsity, 32–-100\% of the weights removed at each pruning step had been regrown in the immediately preceding regrowth step.
Such pruning of recently-regrown (hence untrained) weights is then not the major source of information loss, but rather the weight removal stage of the replacement mechanism. 
A separate experiment supports this: when GraNet is trained without replacement (equivalently the gradual magnitude pruning, GMP), this indeed yields a worse PrIm than original GraNet (with replacement) when the latter is measured after pruning alone (dotted vs. purple lines in~\Cref{fig:pruning_impact_epoch}(a-b)).

\begin{figure*}
    \centering
      \includegraphics[width=0.8\textwidth]{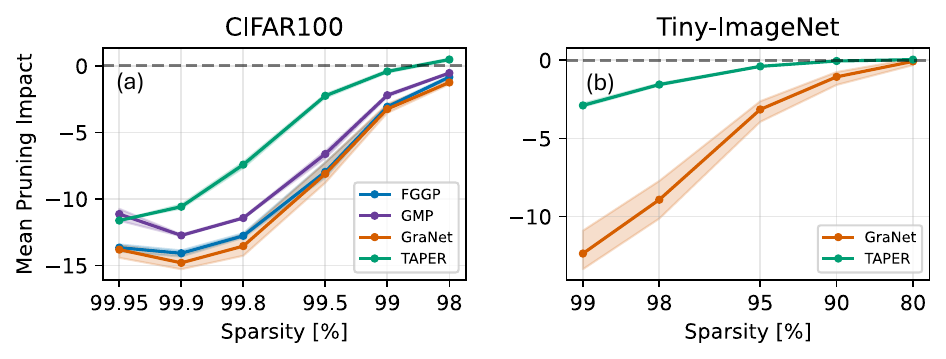}
    \caption{Averaged pruning impact of models at different sparsities.
    The aggregated PrIms are compared on (a)~CIFAR100 with ResNet50 and (b)~Tiny--ImageNet with ConvNeXt--Tiny.}
   \label{fig:pruning_impact_avg}
\end{figure*}

The mean PrIm for every tested sparsity further supports this, as visualized in~\Cref{fig:pruning_impact_avg}.
Surprisingly, at relatively low sparsities of 98\% for CIFAR100 and 80\% for tiny--ImageNet, PrIm for TAPER even stays positive-valued for a majority of pruning iterations, indicating that TAPER's impact scoring identifies weights whose removal \emph{increases} network performance.
This is an interesting direct observation that pruning may not always cause damage, and can even improve accuracy in certain cases when performed effectively.

\begin{figure*}
    \centering
    \includegraphics[width=\textwidth]{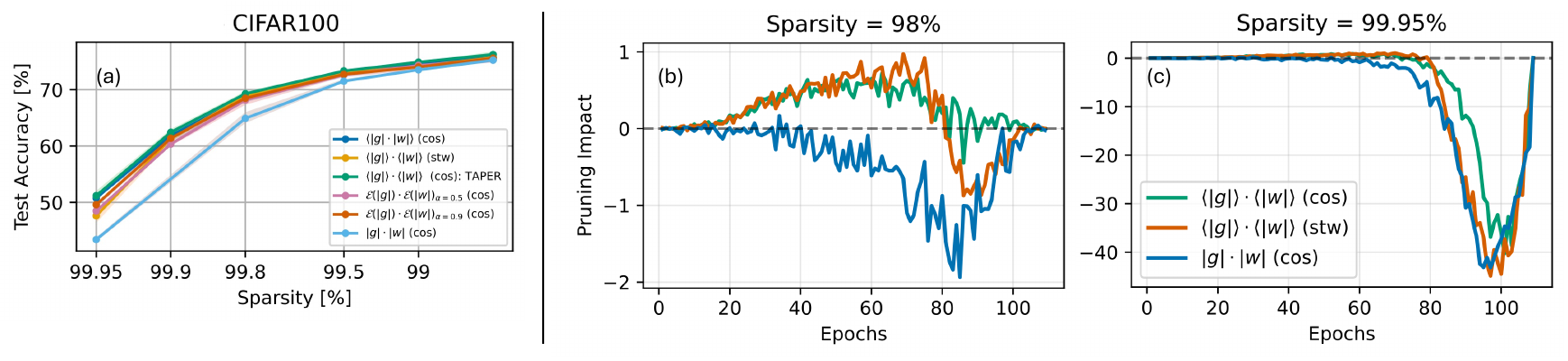}
    \caption{Visualizations of accuracy (a) and PrIm (b-c) for a chosen set of ablation experiments on CIFAR100 with ResNet50.}
    \label{fig:ablation}
\end{figure*}

\paragraph{Ablations} To compare training configurations, different aggregation methods, and aggregation applied to other importance scores, we performed an ablation study.
The results are presented in~\Cref{tab:ablation} and~\Cref{fig:ablation}.
\begin{table*}
\newlength{\arrl}
\settowidth{\arrl}{$\langle|w|\rangle$}
\newlength{\arrh}
\settowidth{\arrh}{$|w|:FGGP$}
\newcommand{\arr}[2]{\makebox[\arrl][r]{#1}$\rightarrow$\makebox[\arrh][l]{#2}}
    \centering
    \caption{Accuracy (mean$\pm$std) of ablations with ResNet50 trained on CIFAR100 with pruning after each epoch ($\Delta t=391$) and cosine LR if not specified otherwise (ex. stw). $\mathcal{E}$ denotes exponential moving average, $\langle \cdot \rangle$ denotes the mean, $\rightarrow$ denotes ranking in two steps and $replace$ denotes the replace operation utilized by GraNet~\cite{liu2021granet}.}
    \label{tab:ablation}
    \def\arraystretch{1.2}
       \resizebox{\textwidth}{!}{\begin{tabular}{@{}c@{}|r@{$ \cdot$}l|cccccc|}
        \hline
         & \multicolumn{2}{c|}{}
         & \multicolumn{6}{c|}{Sparsity} \\
         & \multicolumn{2}{c|}{Pruning Method} & 99.95\,\% & 99.90\,\% & 99.80\,\% & 99.50\,\% & 99.00\,\% & 98.00\,\% \\
        \hline
        \hline
        \multirow{4}{*}{\rotatebox{90}{\makecell{TAPER var.}}}& $\langle |g| \rangle$ & $\langle |w| \rangle$ : TAPER  & \textbf{51.18 $\pm$ 0.75} & \textbf{62.44 $\pm$ 0.49} & \textbf{69.28 $\pm$ 0.39} & \textbf{73.34 $\pm$ 0.14} & \textbf{74.89 $\pm$ 0.04} & \textbf{76.24 $\pm$ 0.45} \\
        &$\langle |g| \rangle$ & $\langle |w| \rangle_{\Delta t=1000}$ & 49.06 $\pm$ 0.80 & \textbf{62.07 $\pm$ 0.06} & 68.46 $\pm$ 0.13 & 72.99 $\pm$ 0.43 & 74.50 $\pm$ 0.27 & 75.63 $\pm$ 0.37 \\
        &$\langle |g| \rangle$ & $\langle |w| \rangle _\mathrm{stw}$ & 47.62 $\pm$ 1.10  & 61.29 $\pm$ 0.57 & 68.85 $\pm$ 0.69 & 72.99 $\pm$ 0.58 & 74.16 $\pm$ 0.61 & 75.69 $\pm$ 0.53 \\
        &$\langle |g| \rangle$ & $\langle |w| \rangle_\mathrm{replace}$ & 26.49 $\pm$ 3.9 & 49.99 $\pm$ 2.36 & 68.12 $\pm$ 1.11 & \textbf{74.05 $\pm$ 0.72} & 74.65 $\pm$ 0.49 & 75.59 $\pm$ 0.94 \\
        \hline
        \hline
        \multirow{4}{*}{\rotatebox{90}{\makecell{Aggregation}}}&$|g|$ & $|w|$ & 43.41 $\pm$ 0.38 & 55.56 $\pm$ 0.82 & 64.91 $\pm$ 1.00  & 71.52 $\pm$ 0.33 & 73.53 $\pm$ 0.09 & 75.24 $\pm$ 0.53 \\ 
        &$\langle |g|$ & $|w| \rangle$ & \textbf{50.77 $\pm$ 0.30} & 61.86 $\pm$ 1.00 & 68.67 $\pm$ 0.80 & 72.67 $\pm$ 0.31 & 74.73 $\pm$ 0.22 & 75.70 $\pm$ 0.79 \\
        &$\langle |g| \rangle$ & $|w|$ & 49.70 $\pm$ 0.74 & 61.22 $\pm$ 0.21 & 68.50 $\pm$ 0.31 & 72.90 $\pm$ 0.64 & 74.02 $\pm$ 0.48 & 75.23 $\pm$ 0.31 \\
        &$|g|$ & $\langle |w| \rangle$ &43.48 $\pm$ 0.74 & 54.95 $\pm$ 0.21 & 64.31 $\pm$ 0.16 & 71.30 $\pm$ 0.83 & 73.79 $\pm$ 0.44 & 74.99 $\pm$ 0.33 \\
        \hline
        \hline
        \multirow{4}{*}{\rotatebox{90}{\makecell{EMA}}}&$\mathcal{E}(|g|)$ & $\mathcal{E}(|w|)_{\alpha=0.995}$& \textbf{50.82 $\pm$ 0.27} & \textbf{62.03 $\pm$ 0.37} & \textbf{69.05 $\pm$ 0.40} & 72.80 $\pm$ 0.45 & 74.27 $\pm$ 0.58 & 75.58 $\pm$ 0.41 \\
        & $\mathcal{E}(|g|)$ & $\mathcal{E}(|w|)_{\alpha=0.99}$ & \textbf{50.80 $\pm$ 0.57} & 61.94 $\pm$ 0.56 & 68.84 $\pm$ 0.04 & 72.95 $\pm$ 0.68 & 74.32 $\pm$ 0.92 & 75.75 $\pm$ 0.65 \\
        &$\mathcal{E}(|g|)$ & $\mathcal{E}(|w|)_{\alpha=0.9}$ & 49.60 $\pm$ 0.49 & 61.40 $\pm$ 0.59 & 68.49 $\pm$ 0.42 & 72.73 $\pm$ 0.49 & 74.04 $\pm$ 0.51 & 75.59 $\pm$ 0.54 \\
        &$\mathcal{E}(|g|)$ & $\mathcal{E}(|w|)_{\alpha=0.5}$ & 48.48 $\pm$ 0.32 & 60.35 $\pm$ 0.32 & 68.16 $\pm$ 0.77 & 72.65 $\pm$ 0.30 & 74.31 $\pm$ 0.30 & 75.32 $\pm$ 0.45 \\
        \hline
        \hline
         \multirow{6}{*}{\rotatebox{90}{\makecell{Importance scores}}}&\multicolumn{2}{c|}{\makebox[\arrh][l]{$|w|$ : GMP}}& 33.38 $\pm$ 0.66 & 53.84 $\pm$ 0.43 & 65.05 $\pm$ 0.18 & 71.71 $\pm$ 0.61 & 73.87 $\pm$ 0.14 & 75.18 $\pm$ 0.71 \\
        &\multicolumn{2}{c|}{\makebox[\arrh][l]{$\langle|w|\rangle$}}   & 34.73 $\pm$ 0.19 & 54.43 $\pm$ 0.39 & 66.31 $\pm$ 0.79 & 72.08 $\pm$ 0.41 & 73.86 $\pm$ 0.14 & 75.31 $\pm$ 0.50 \\
        &\multicolumn{2}{c|}{\arr{$ |g| $}{$ |w| $ : FGGP}} & 43.02 $\pm$ 0.19 & 57.83 $\pm$ 0.39 & 67.17 $\pm$ 0.37 & 71.96 $\pm$ 0.04 & 73.8 $\pm$ 0.15 & 74.56 $\pm$ 0.29\\
        &\multicolumn{2}{c|}{\arr{$\langle|g|\rangle$}{$\langle|w|\rangle$}}   & 48.57 $\pm$ 0.34 & 60.37 $\pm$ 0.26 & 68.12 $\pm$ 0.27 & 73.05 $\pm$ 0.24 & 74.46 $\pm$ 0.41 & \textbf{76.03 $\pm$ 0.58} \\
        &\multicolumn{2}{c|}{\arr{$|w|$}{$|g|$}} & 46.11 $\pm$ 0.83 & 58.50 $\pm$ 0.32 & 66.97 $\pm$ 0.54 & 72.47 $\pm$ 0.43 & 73.90 $\pm$ 0.17 & 75.32 $\pm$ 0.29 \\
        &\multicolumn{2}{c|}{\arr{$\langle|w|\rangle$}{$\langle|g|\rangle$}}   & 49.13 $\pm$ 0.26 & 61.29 $\pm$ 0.25 & 68.73 $\pm$ 0.35 & \textbf{73.39 $\pm$ 0.31} & \textbf{74.88 $\pm$ 0.64} & \textbf{75.93 $\pm$ 0.18} \\
        \hline
    \end{tabular}}
\end{table*}
Among the TAPER versions evaluated, TAPER combined with GraNet's \emph{replace} operation yields substantially inferior results in the highest-sparsities. 
GraNet showed that such replacement operation improves the performance of GMP alone.
Our results suggest that the improvement comes mainly from the gradient information introduced during the replacement.
TAPER already selects the pruned weights using both weight and gradient information.
Thus, adding back weights seems not necessary, \eg to recover from earlier suboptimal decisions.
The ablation further supports the choice of 1~epoch as the pruning step compared to 1000 batches as proposed for GraNet.

Instantaneous importance scoring without aggregation \big($|g|$$\cdot$$|w|$\big) yields inferior results, highlighting the value of TAPER's aggregation approach.
We also tested aggregating after multiplying the terms \big($\langle |g|\cdot|w| \rangle$\big), similar to an unsigned variant of the movement pruning score~\cite{sanh2020movement}.
This performed worse than TAPER's aggregate-then-multiply approach for all tested sparsities. 
Seed-level comparison of these results, presented in~\Cref{apx:before_vs_after}, further supports aggregating before multiplication.
This can be explained by multiplication amplifying batch-level noise in the components if aggregation is not performed before multiplication.
Moreover, comparing accuracies for $ |g| \cdot \langle |w| \rangle$ and $ \langle|g| \rangle \cdot |w| $ indicates that gradient aggregation is more beneficial than weight aggregation.

\Cref{fig:ablation}~(b-c) presents PrIm for selected ablations. 
Compared to no aggregation, the proposed score aggregation is seen to provide less damage (@99.95\%) and even improvement (@98\%) in accuracy.
Comparing LR schedules, a large drop in PrIm is observed around epoch 80 for stepwise (stw) LR decay, which reduces LR by a factor of 10 at epoch 80. 
This highlights the importance of a large enough learning rate to facilitate parameter recovery in between pruning iterations, and the value of a smooth LR change as in cosine scheduling.

We also tested aggregation by EMA, $\mathcal{E}(|w|)_t=\alpha \mathcal{E}(|w|)_{t-1}+(1-\alpha)|w_t|$\big), with different exponential weights $\alpha$=\{0.5,0.9,0.99,0.995\}.
In comparison, note that PLATON~\cite{zhang2022platon} uses $\alpha=0.85$.
At limit case, a smaller EMA $\alpha$ approaches instantaneous importance scoring without any aggregation, hence with low accuracy.
Larger $\alpha$ values are seen to yield better performance,  highlighting the importance of a longer aggregation horizon.
TAPER's mean operation achieves this with equal contributions from the aggregated samples.

We studied the effect of aggregation also on other common importance scores for gradual pruning, including GMP with weight magnitude ($|w|$) pruning and the two-step metric used by FGGP~\cite{zhu2025fggp} ($|g| \rightarrow |w|$). 
The results display the usefulness of aggregation also for a broader set of importance scores.

\section{Discussion and Conclusion}
In this paper, we present TAPER as a method for gradual pruning based on first-order Taylor-expansion-inspired importance scores. 
Our results demonstrate that first-order information can provide effective guidance for gradual pruning and, in particular, that combining gradient- and weight-based information can yield robust pruning decisions across architectures and datasets. 
These results suggest that both the current parameter values and their local sensitivity provide useful and complementary signals for identifying parameters to prune, especially at high sparsities.

Moreover, aggregation of importance scores is shown to be beneficial when combining gradient and weight information as well as for a broader set of importance scores. 
This reduces the sensitivity of pruning decisions to noisy gradients, sign changes in weights, and batch-to-batch variations, thereby making the resulting importance estimates more robust.
The findings highlight that the effectiveness of an importance score depends not only on the nature of its information source, but also on how this information is functionalized.
Our ablations show that aggregating the gradient and weight magnitudes separately before multiplication gives a small but consistent improvement compared to aggregation performed after multiplication, also supported by seed-level comparisons.
This suggests that the benefit of aggregation is not solely attributable to smoothing the importance score.
A plausible explanation for the superiority of aggregating before multiplication is that batch-level fluctuations in either component are amplified by multiplication, whereas robustly smoothing the components before multiplication produces more stable final estimates.

We further introduce Pruning Impact (PrIm), which is a direct measure of parameter removal effect on network performance.
This acts as a pruning analysis tool in addition to the final accuracy alone.
At 98\% sparsity, the final accuracies of GraNet and TAPER are too close to draw direct conclusions, yet PrIm (\Cref{fig:pruning_impact_epoch}(a)) already shows that TAPER better identifies which weights to remove. 
At higher sparsities, this advantage also appears in the final accuracy.
Moreover, we have used PrIm to isolate the separate effects of pruning and weight replacement in GraNet, motivating potential future experiments on how the two interact.
Our PrIm results also demonstrate that LR scheduling may substantially affect the model's ability to recover between pruning iterations, particularly following an abrupt stepwise LR decay. This highlights that, although importance scoring determines which parameters are removed, the overall optimization dynamics determine how well the remaining network can recover from such damage, suggesting that their interdependence needs to be further studied.
Future pruning work should also very clearly report these crucial implementation choices.
Although PrIm is a step towards studying pruning choices, it cannot isolate those entirely since the instantaneous network state is also determined cumulatively, hence been affected from other surrounding methodological choices.
Furthermore, PrIm cannot capture subsequent network recovery potential, nor whether the resulting pruned network is more or less serviceable by future training or pruning. 

Although our evaluation focused on dense-to-sparse gradual pruning, the proposed methods of TAPER are similarly applicable for sparse-to-sparse training as well.


\bibliographystyle{IEEEtran}
\bibliography{references}
\newpage
\appendix
\section{Appendix}
\subsection{Training Configurations}
\label{apx:train_conf}
Training configurations for TAPER on all dataset/network pairs used are presented in~\Cref{tab:training_config}. 
For all datasets except ImageNet--1K, a batch size of 128 was used, and TAPER is used with a cosine LR decay when no other decay approach is specified, \eg stepwise as ``(stw)''.
Moreover, an SGD optimizer was used for CIFAR experiments, while AdamW was used for training on Tiny--ImageNet and ImageNet with $\beta_1=0.9, \beta_2= 0.999$.
For ImageNet-1-K, an 8-epoch learning rate warmup and a batch size of 256 were used.
Optimizer weight decay parameters are tabulated.
Further, to replicate the proposed training pipeline of ConvNeXt--Tiny, the following augmentations were used for Tiny--ImageNet: randomized crop (scale $0.8-1.0$), random horizontal flip ($p=0.5$), random erasing ($p=0.25$) and RandAugment (number of options=2, magnitude=9).
Label smoothing was used with a probability of 0.1 and batch-level mixup ($\alpha=0.2$) and cutmix ($\alpha=1.0$) augmentation were applied with a probability of 1.0 and a switching probability of 0.5.
Augmentation strength from the original ConvNeXt paper~\cite{liu2022convnext} is herein modified to suit Tiny--ImageNet.
For ImageNet--1K experiments, augmentation hyperparameters were taken directly from~\cite{liu2022convnext}.
For GraNet and FGGP, these same training configurations were used except for keeping, for CIFAR experiments, their originally utilized $\Delta t= 1000$ and stepwise learning rate (LR) schedule where LR decreased twice by a factor of 10 after 50\% and 75\% of training. 
The effects of these are studied via our ablations.
For FGGP and GraNet, we used their suggested cross-step parameter removal selection rate of 50\%.

\begin{table*}[ht]
    \centering
    \caption{TAPER hyperparameters for datasets and network architectures. 
    }
    \label{tab:training_config}
    \def\arraystretch{1.2}
    \resizebox{\textwidth}{!}{\begin{tabular}{|c c|c c c c c|}
        \hline
        & & Learning & \#Epochs & \#Epochs & Pruning step & Weight \\
        Dataset & Network & rate range & all & fine-tuning & $\Delta t$ [batches] & decay\\ 
        \hline
        CIFAR10 & VGG19 & $10^{-1} \rightarrow 10^{-3}$&160&50&1\,epoch: 391 & $5 \cdot 10^{-4}$\\
        CIFAR100 & VGG19 & $10^{-1} \rightarrow 10^{-3}$&160&50&1\,epoch: 391& $5 \cdot 10^{-4}$\\
        CIFAR100 & ResNet50 & $10^{-1} \rightarrow 10^{-3}$&160&50&1\,epoch: 391 & $5 \cdot 10^{-4}$\\
        Tiny--ImageNet & ConvNeXt--Tiny &$3$$\cdot$$10^{-4} \rightarrow 10^{-6}$&200&60&4\,epochs: 3128 & $5 \cdot 10^{-2}$\\
        ImageNet--1K & ConvNeXt--Tiny & $2.5$$\cdot$$10^{-4} \rightarrow 10^{-6}$ &100&30& 1 epoch: 5004 & $5 \cdot 10^{-2}$\\
        \hline
    \end{tabular}}
\end{table*}

\subsection{GraNet immediate re-pruning}
\label{apx:granet-regrow}
\begin{figure*}[h]
    \centering
    \includegraphics[width=0.8\linewidth]{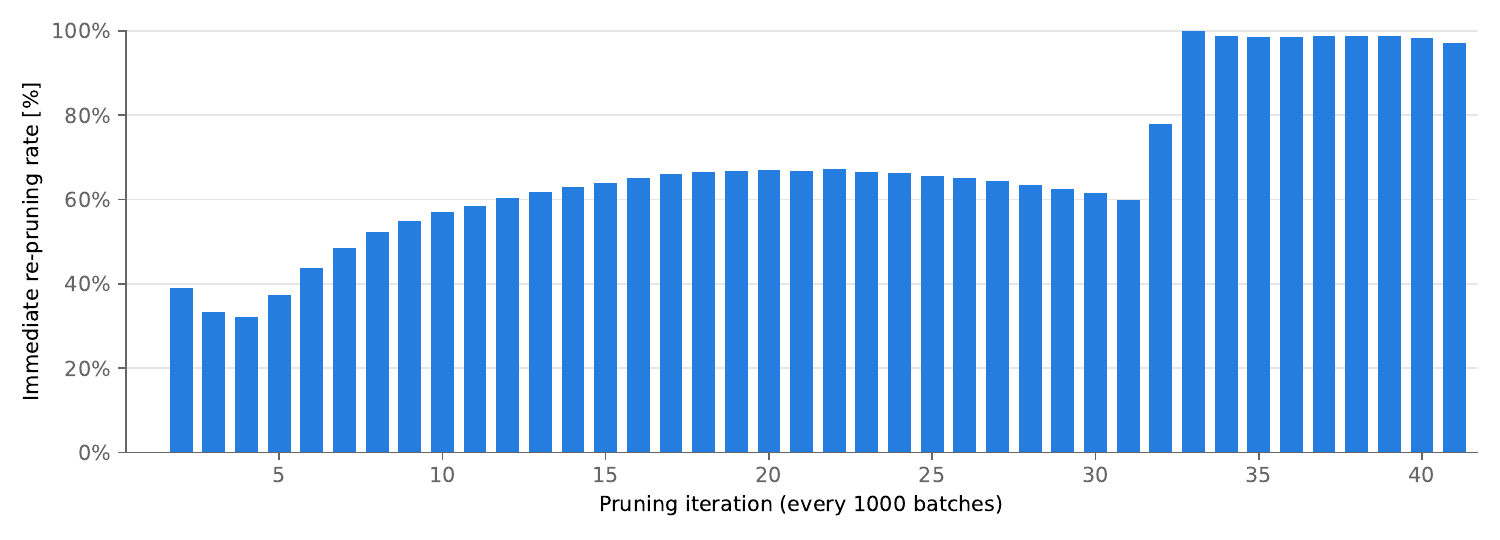}
    \caption{Percentage of pruned weights at each pruning step of GraNet that were added back in the immediately preceding replacement operation when pruning ResNet50 to 98\% sparsity while training on CIFAR100.}
    \label{fig:repruned}
\end{figure*}

We investigate the interaction between GraNet's pruning and replacement mechanism by analyzing how many regrown weights are directly removed in the subsequent pruning step.
As seen in~\Cref{fig:repruned}, from the second pruning step on, $>$32\% of the weights removed at each pruning step had been grown in the immediately preceding regrowth step.
Indeed, in later iterations almost 100\% of those are pruned immediately. 
This can be explained by the regrown weights not having much time or tendency to change their values from their growth initialization at zero, especially with the lower learning rate in later epochs, hence the next pruning picking them by their low weight magnitude. 

\subsection{Aggregating Before vs. After Multiplying the Terms}\label{apx:before_vs_after}
\begin{figure*}[ht]
    \centering
    \includegraphics[width=0.75\linewidth]{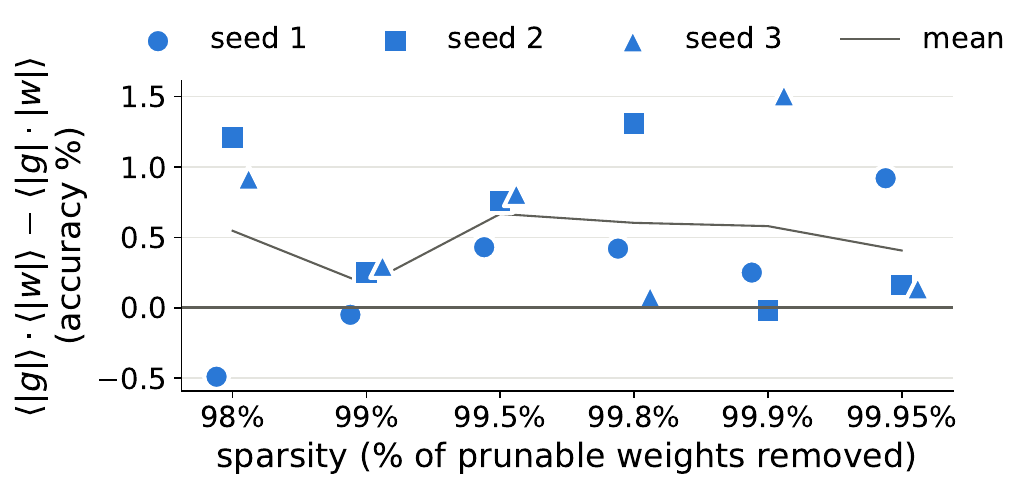}
    \caption{Seed-wise comparisons of pruning with aggregation before and after multiplying the weight and gradient values when pruning ResNet50 while training on CIFAR100. }
    \label{fig:seedcomp}
\end{figure*}

To further analyse the difference between aggregation methods, we provide seed-level comparisons for CIFAR100 when pruning ResNet50 in~\Cref{fig:seedcomp}. 
This shows that aggregating before multiplying the weight and gradient scores \big($\langle |g| \rangle \cdot \langle |w| \rangle$\big) is favorable in 15 cases; for one seed at 99\% and 99.90\% they perform similarly, and for one seed at 98\% sparsity, aggregating after \big($\langle |g| \cdot |w| \rangle$\big) is slightly superior.

\subsection{Aggregation vs No Aggregation}   
\begin{figure*}
    \centering\includegraphics[width=0.75\textwidth]{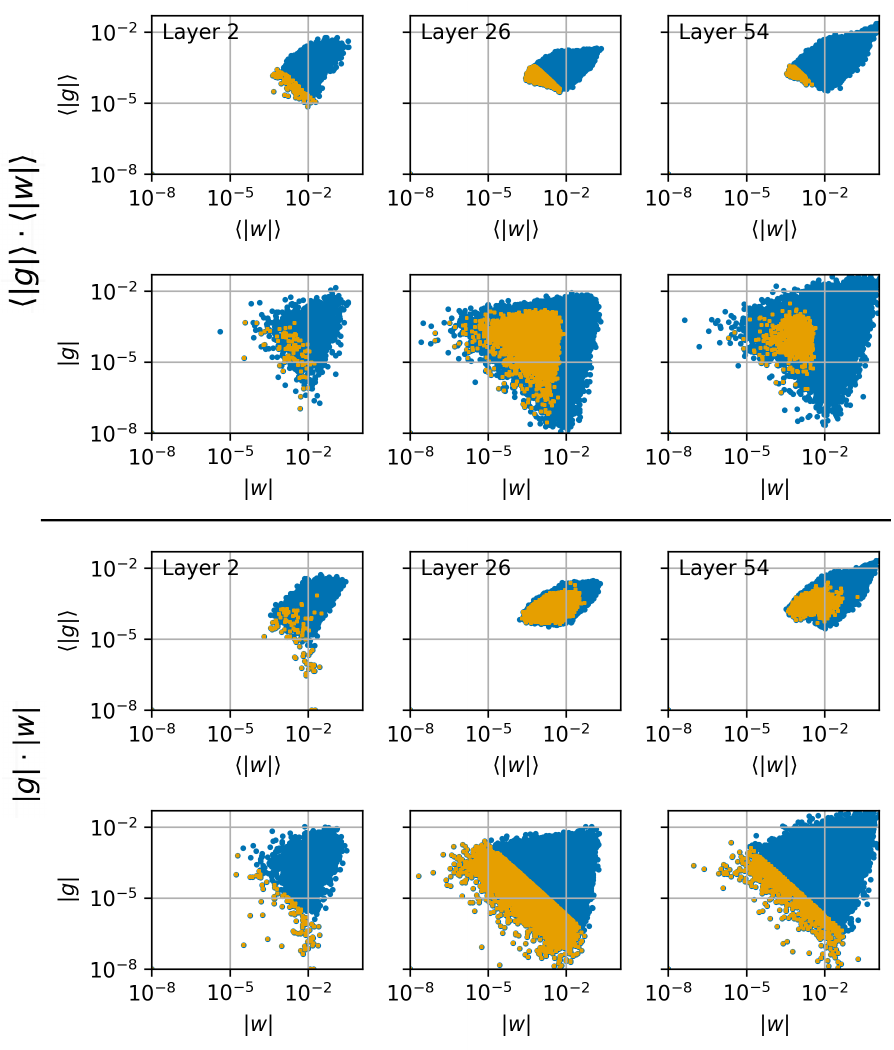}
        \caption{Scatter plots comparing the properties of the weights in three ResNet50 layers (early @ Layer\,2, mid @ Layer\,26, and late @ Layer\,54 in the architecture) at epoch 20 of CIFAR100 training, when using a TAPER importance score based on (top) aggregated values $\langle |g| \rangle \cdot \langle |w| \rangle$ and (bottom) last-batch $|g|\cdot |w|$ for pruning.
        Each dot represents one weight, where orange indicates those chosen for pruning while blue marks the remaining ones.
        Weights are compared for their epoch-aggregated $\langle|\cdot|\rangle$ vs. last-batch $|\cdot|$ values.
        }
        \label{fig:scatter}
\end{figure*}

\Cref{fig:scatter} provides further insight into the mechanisms of parameter aggregation by plotting weight and gradient magnitudes for pruned and non-pruned weights at early, mid, and late network layers.
These plots demonstrate the noisy nature of weight and gradient magnitudes and how pruning based on only information from the last batch may remove weights despite their relatively large average weight and/or gradient magnitude, which in turn indicates that the corresponding parameters are potentially important and/or not converged.
When using aggregated importance, the weights with currently small magnitudes or gradients are still kept if they have historically large values across the earlier batches.

\begin{figure*}
    \centering
    \includegraphics[width=\textwidth]{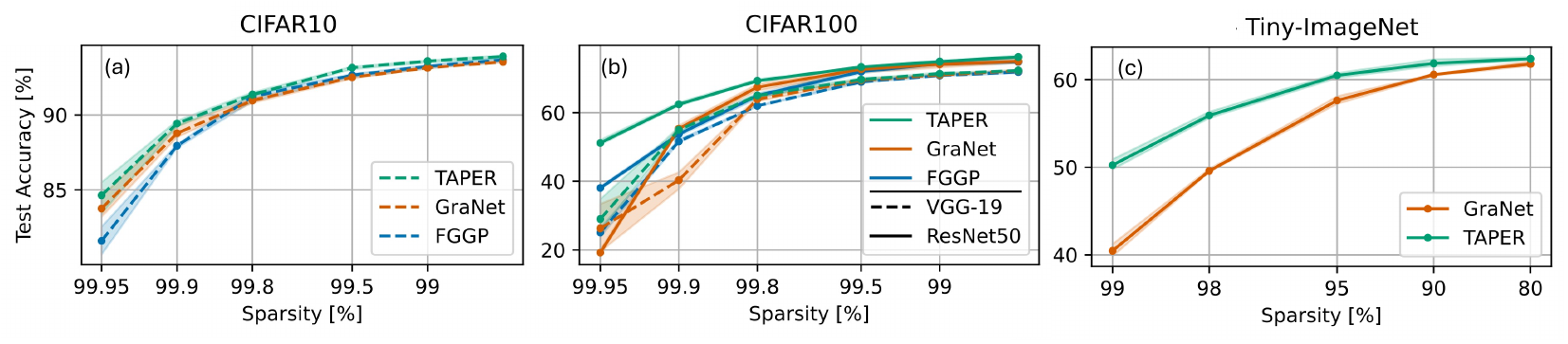}
    \caption{Accuracy of pruned models at different sparsity levels showing mean and min--max of three seeds.
    TAPER is compared against GraNet and FGGP as state-of-the-art in gradual pruning (a)~on CIFAR10 with VGG19 and (b)~on CIFAR100 with both VGG19 and ResNet50.
    (c)~TAPER is compared to the closest prior method, GraNet, on Tiny--ImageNet.}
    \label{fig:acc}
\end{figure*}

\end{document}